\documentclass[conference]{IEEEtran}
\usepackage{times}
\usepackage[numbers]{natbib}
\usepackage{multicol}
\usepackage[bookmarks=true]{hyperref}
\usepackage{booktabs}
\usepackage{amsmath,amssymb}
\usepackage{graphicx}
\usepackage{xcolor}
\usepackage{tikz}

\begin{document}

\title{ReFlex: Real-Time Failure Monitoring and Pose-Adaptive Recovery Across Tasks}
\author{
\authorblockN{
Tuyun Shang$^{1,*}$, Lei Zhang$^{2,*}$, Zeyu Zhang$^{1}$, Bo Yue$^{3}$,\\
Yan Ding$^{4}$, Wei Zhai$^{1,\dagger}$, Yang Cao$^{1}$, Zheng-Jun Zha$^{1}$
}
\authorblockA{
$^{1}$University of Science and Technology of China \quad
$^{2}$Xi'an Jiaotong-Liverpool University \\
$^{3}$The Chinese University of Hong Kong, Shenzhen \quad
$^{4}$State University of New York at Binghamton \\
$^{*}$Equal contribution. \quad $^{\dagger}$Corresponding author: \texttt{wzhai056@ustc.edu.cn}
}
}
\maketitle

\begin{abstract}
Despite rapid progress in robot policy learning, learned robot policies still remain brittle under train-to-deployment distribution shifts. Existing human-in-the-loop remedies such as HG-DAgger rely on continuous human oversight to intervene and collect out-of-distribution (OOD) corrections, which is difficult to scale and remains tightly bound to specific tasks and scenes. To address these limitations, we introduce \textbf{ReFlex}, an \emph{agent-in-the-loop} paradigm for real-time failure monitoring and pose-adaptive recovery without human intervention at runtime. ReFlex pairs a real-time multimodal risk monitor, trained once on natural source-task failures and calibrated on unseen tasks using only existing offline demonstrations, with a demo-anchored, pose-adaptive recovery pipeline operating directly on raw RGB-D observations. Across held-out tasks on single-arm (LIBERO-10) and bimanual (RoboTwin) benchmarks, the monitor runs at \textbf{0.18\,s} per decision (roughly \textbf{13$\times$} faster than a frontier VLM) and achieves \textbf{74--93\%} failure recall at \textbf{4--13\%} false-alarm rates without any target-task failure data. On unseen LIBERO-Object tasks, closed-loop monitoring and single-pass RGB-D recovery increase task success from \textbf{66.6\%} to \textbf{83.8\%} with no runtime human intervention or simulator state, more than halving the failure rate. More broadly, this agent-in-the-loop paradigm can autonomously collect OOD recovery data for recursive self-improvement during training, and provide real-time safety alerting with autonomous recovery during deployment.
\end{abstract}

\IEEEpeerreviewmaketitle

% =====================================================================================================================
% =====================================================================================================================
\section{Introduction}
\label{sec:intro}

Modern robot policies, from imitation learning and reinforcement learning to vision--language--action (VLA) models \citep{black2025pi0,pi05} and world action models, perform well in distribution, yet often fail under train-to-deployment shifts \citep{zhou2025liberopro}. Minor variations in object placement, contact dynamics, or scene layout push deployment scenes out of distribution, where policies trained primarily on successful trajectories rarely self-correct and instead stall or compound errors. Traditional \emph{human-in-the-loop} methods such as HG-DAgger \citep{kelly2019hgdagger} and SIRIUS \citep{liu2023sirius} bridge this gap via continuous human oversight to interrupt failing rollouts and teleoperate corrections, yet keeping a human in the loop does not scale.

\begin{figure}[t]
\centering
\includegraphics[width=0.98\columnwidth]{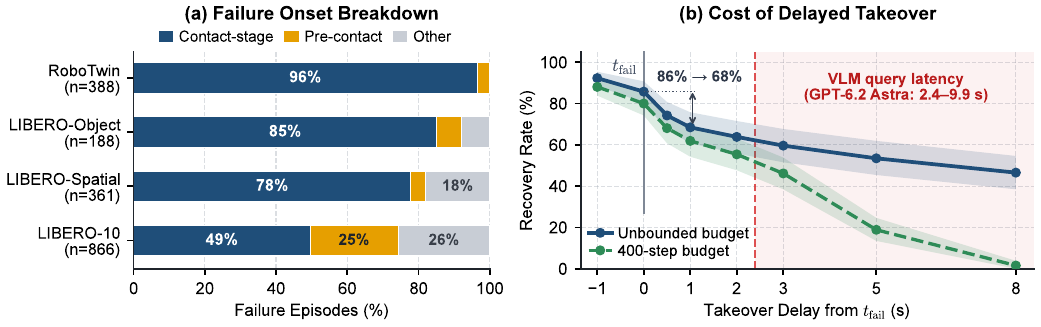}
\caption{\textbf{Why real-time contact monitoring matters.}
\textbf{(a) Failure-onset breakdown:} First errors concentrate in the contact stage: 85\% on LIBERO-Object, 78\% on LIBERO-Spatial, 96\% on RoboTwin, and 49\% on long-horizon LIBERO-10 alongside 51\% pre-contact stalls or fixture and placement errors, where $n$ denotes audited failure episodes per benchmark.
\textbf{(b) Cost of delayed takeover:} Across 130 natural LIBERO-Object failures, we trigger the same recovery at eight fixed delays from $-1$\,s to 8\,s relative to failure onset $t_{\mathrm{fail}}$, with shaded 95\% confidence intervals. Delaying takeover from 0\,s to 1\,s drops uncapped recovery from 86\% to 68\% and recovery within 400 steps from 80\% to 62\%. By the time a VLM query returns in the red region, recovery chances have already dropped sharply.}
\label{fig:phase_breakdown}
\end{figure}

Recent work automates this oversight, progressing from risk-gated queries \citep{hoque2021thriftydagger} and runtime failure detectors \citep{xu2025faildetect,gu2025safe,schneider2026rafail,ma2026failurespot} leaving recovery manual, to closed-loop frameworks such as RESETTLE \citep{chen2026resettle}, DiMuRe \citep{yi2026dimure}, and Recova \citep{liu2026recova} that pair vision--language model (VLM) monitors with recovery skills. Yet these systems assume replacing human oversight requires heavy runtime semantic reasoning and task-specific recovery training, breaking down in two ways. First, general-purpose VLMs run on a multi-second timescale: Recova queries every 10--20\,s at 4.5\,s median latency \citep{liu2026recova}, whereas physical contact errors unfold in fractions of a second and quickly turn unrecoverable (Fig.~\ref{fig:phase_breakdown}b). Second, scaling to unseen tasks remains fragile: learned monitors suffer score shifts without per-task recalibration, while recovery modules require task-specific training or human teleoperation for missing skills \citep{chen2026resettle,liu2026recova}.

Auditing natural $\pi_{0.5}$ \citep{pi05} rollouts, including converged checkpoints, reveals that 78--96\% of single-stage failures are physical, contact-rich events such as missed grasps, pushes, tip-overs, drops, or failed releases (Fig.~\ref{fig:phase_breakdown}a). Because these anomalies are local and visual--kinematic rather than semantic, catching them calls for a fast, task-agnostic reflex instead of slow VLM deliberation, enabling one monitor to transfer without target failure data. Moreover, existing offline demonstrations already provide nominal bounds for alarm calibration and grasp priors for spatial recovery.

\begin{figure*}[t]
\centering
\includegraphics[width=0.95\textwidth]{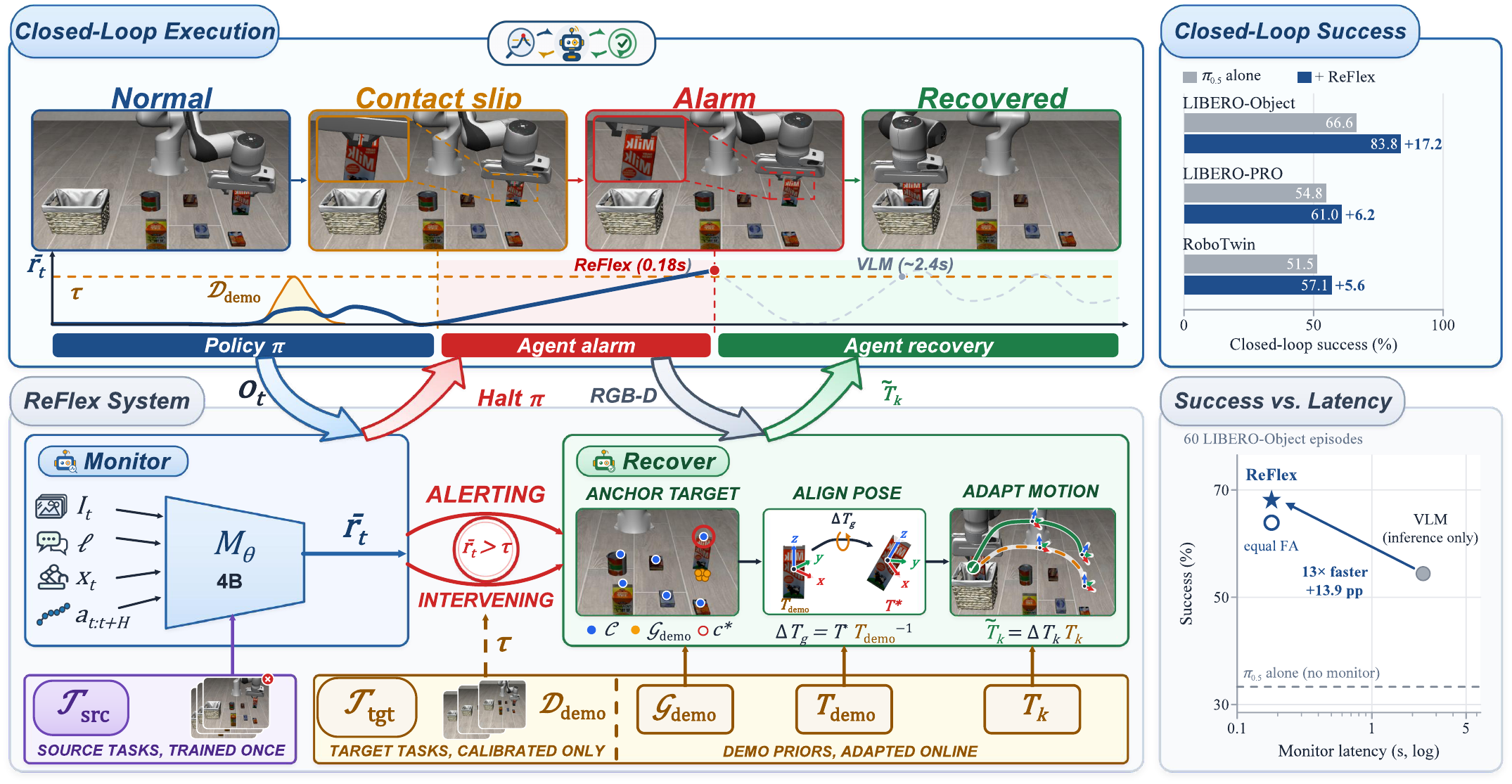}
\caption{\textbf{Overview of ReFlex.}
\textbf{Top-left:} ReFlex monitors frozen $\pi$ in 0.18\,s and halts it once failure risk $\bar{r}_t > \tau$, catching contact slips well before $\sim$2.4\,s VLM queries.
\textbf{Bottom-left:} Trained once on $\mathcal{T}_{\mathrm{src}}$ and frozen on unseen $\mathcal{T}_{\mathrm{tgt}}$, the 4B monitor $M_\theta$ calibrates $\tau$ from offline demos $\mathcal{D}_{\mathrm{demo}}$; RGB-D recovery reuses $\mathcal{G}_{\mathrm{demo}}, T_{\mathrm{demo}}, T_k$ to locate $c^*$, align $T_{\mathrm{demo}}$ to $T^*$, and execute $\tilde{T}_k = \Delta T_k\,T_k$.
\textbf{Top-right:} ReFlex lifts closed-loop success over $\pi_{0.5}$ alone on unseen single-arm and bimanual tasks without simulator state.
\textbf{Bottom-right:} On 60 failure-enriched episodes with the same controller, ReFlex runs 13$\times$ faster and beats an inference-only VLM; the star shows demo calibration and the open circle matches VLM false alarms.}
\label{fig:overview}
\end{figure*}

Guided by this insight, we introduce \textbf{ReFlex} (Fig.~\ref{fig:overview}), an \emph{agent-in-the-loop} paradigm replacing runtime human oversight with an autonomous takeover agent. Our \textbf{central hypothesis} is that a compact 4B visual--kinematic monitor trained once on natural source-task failures can detect contact anomalies across unseen tasks in real time, while existing target demonstrations suffice both to calibrate false-alarm thresholds without target failure data and to anchor human-free RGB-D recovery. ReFlex supports both real-time safety with autonomous recovery during deployment and autonomous out-of-distribution (OOD) data collection for recursive self-improvement during training. We detail the full methodology and present initial simulation evidence on LIBERO \citep{liu2023libero,zhou2025liberopro} and RoboTwin \citep{chen2025robotwin2} to validate this hypothesis. Our contributions are:
\begin{itemize}
\item \textbf{Real-Time Reflex Monitoring:} A 4B-param monitor evaluates visual history, proprioception, and candidate actions in 0.18\,s, roughly 13$\times$ faster than a frontier VLM, while outperforming real-latency VLM monitoring by 9.5 points in closed-loop recovery.
\item \textbf{Demo-Only Onboarding:} Kept frozen after source training, the monitor transfers across held-out tasks, unseen task families, and swapped layouts with 0.90--0.98 AUROC, catching 74--93\% of failures at 4--13\% false alarms on LIBERO-10 and RoboTwin via demonstration-only calibration.
\item \textbf{Human-Free Recovery:} Without policy fine-tuning, per-task recovery training, or runtime simulator state, our RGB-D spatially adaptive recovery lifts LIBERO-Object success from 66.6\% to 83.8\%, while also improving strong policies on LIBERO-PRO Spatial swaps and bimanual RoboTwin.
\end{itemize}
% =====================================================================================================================
% =====================================================================================================================
\section{Method}
\label{sec:method}

\subsection{Problem Formulation}
\label{sec:method_problem}

Consider a frozen base policy $\pi$ deployed on an unseen target task $\mathcal{T}_{\mathrm{tgt}}$ given only offline demonstrations $\mathcal{D}_{\mathrm{demo}}$. ReFlex pairs a pose-adaptive recovery controller with a risk monitor $M_\theta$ trained once on natural rollouts from source tasks $\mathcal{T}_{\mathrm{src}}$ and kept frozen during deployment. At periodic monitoring steps $t$, $M_\theta$ outputs a failure-risk score $r_t = M_\theta(o_t) \in [0, 1]$ from onboard observations $o_t$ (Sec.~\ref{sec:method_monitor}), which is smoothed via a causal moving average into $\bar{r}_t \in [0, 1]$ (Sec.~\ref{sec:method_calib}). Once $\bar{r}_t$ exceeds a task-specific alarm threshold $\tau \in [0, 1]$ calibrated strictly from $\mathcal{D}_{\mathrm{demo}}$, the agent halts $\pi$ and invokes the controller for single-pass, $\mathcal{D}_{\mathrm{demo}}$-anchored RGB-D recovery (Sec.~\ref{sec:method_recovery}) to finish the task without further queries.

% Directly instantiating our central hypothesis, ReFlex is structured around three deployment requirements, each mapping to one sub-module:
% (i)~\emph{sub-second failure detection} before contact errors turn irreversible, handled by a compact, decoupled multimodal monitor (Sec.~\ref{sec:method_monitor});
% (ii)~\emph{demo-only cross-task onboarding} without target rollouts or failure logs, handled by zero-action threshold calibration (Sec.~\ref{sec:method_calib}); and
% (iii)~\emph{human-free, unprivileged recovery} from onboard RGB-D and proprioception alone, handled by segmented trajectory adaptation (Sec.~\ref{sec:method_recovery}).

\subsection{Real-Time Multimodal Risk Monitor}
\label{sec:method_monitor}

\paragraph{Why a Decoupled Monitor}
Rather than probing internal features of $\pi$ \citep{gu2025safe,ma2026failurespot} or jointly fine-tuning $\pi$ on failure data, we design $M_\theta$ as a standalone, policy-agnostic module for two reasons. First, control and failure monitoring require different temporal contexts: many reactive policies such as $\pi_0$ and $\pi_{0.5}$ condition only on single-step observations, so their internal features lack the multi-frame visual history and motion cues needed to spot contact failures or judge whether $\pi$'s proposed action chunk remains valid. Second, even with temporal feature aggregation, internal probing couples monitoring to a single policy, whereas a decoupled $M_\theta$ trains once on $\mathcal{T}_{\mathrm{src}}$ and transfers frozen across arbitrary policies.

\paragraph{Multimodal Representation and Architecture}
At monitoring step $t$, $M_\theta$ takes a causal input $o_t = (I_t, x_t, a_{t:t+H}, \ell)$. To bound visual token overhead, we tile the $K$ most recent frames across $V$ onboard camera views into a single RGB grid $I_t \in \mathbb{R}^{H_{\mathrm{img}} \times W_{\mathrm{img}} \times 3}$. The prompt $\ell$ pairs the task instruction with a fixed physical-failure query, proprioception $x_t \in \mathbb{R}^{d_x}$ encodes standardized multi-scale relative end-effector displacements and recent gripper states, and $a_{t:t+H} \in \mathbb{R}^{H \times d_a}$ provides $\pi$'s next $H$ candidate actions.

To fuse kinematics into a 4B vision--language backbone of hidden dimension $d$, an MLP projects $x_t$ into a proprioceptive token, while each candidate action $a_{t+i} \in \mathbb{R}^{d_a}$ for $i \in \{0, \dots, H{-}1\}$ is encoded into an action token via
\begin{equation}
\tilde{a}_i = \mathrm{LayerNorm}\!\left(\mathrm{MLP}(a_{t+i}) + e^{\mathrm{step}}_i + e^{\mathrm{seg}}_{s(i)}\right),
\label{eq:action_tok}
\end{equation}
where $e^{\mathrm{step}}_i \in \mathbb{R}^d$ is a learnable step embedding and $e^{\mathrm{seg}}_{s(i)} \in \mathbb{R}^d$ is a learnable binary segment embedding with $s(i) \in \{0, 1\}$ separating the immediate execution prefix from the near-term lookahead suffix. All tokens pass through the backbone in a single forward pass, bypassing autoregressive decoding; a linear--sigmoid head over the final hidden state predicts the active-failure probability $r_t = M_\theta(o_t) \in [0, 1]$. Optionally, when source tasks provide ground-truth object positions, an auxiliary localization head on the same backbone predicts the 3D target offset in the end-effector frame, $\hat{o}_t \in \mathbb{R}^3$, yielding a coarse world-frame target estimate $\hat{p}_{\mathrm{coarse}} \in \mathbb{R}^3$.

\paragraph{Event-Driven Post-Failure Supervision}
Prior to contact, successful and narrowly failing trajectories are often visually indistinguishable, making pre-failure prediction prone to false alarms. We therefore supervise $M_\theta$ for \emph{post-failure event detection} on natural rollouts from $\mathcal{T}_{\mathrm{src}}$ without synthetic perturbations, leveraging its low per-decision latency to flag contact errors immediately after onset while recovery remains viable. Specifically, offline binary labels $y_t \in \{0, 1\}$ mark steps from failure onset until recovery or termination as positive ($y_t{=}1$), mark nominal steps in successful episodes as negative ($y_t{=}0$), and mask ambiguous transitions such as self-recovered slips. These labels are obtained on $\mathcal{T}_{\mathrm{src}}$ from simulator states or video annotation and never required on $\mathcal{T}_{\mathrm{tgt}}$.

Minimizing masked step-level binary cross-entropy $\mathcal{L}_{\mathrm{risk}}(\theta)$ alone yields frequent episode false alarms, as each episode spans dozens of queries where one false spike stops execution. Treating each successful source rollout $\xi^- \in \mathcal{D}_{\mathrm{succ}}$ as a negative bag under multiple-instance learning, we optimize $\mathcal{L}(\theta) = \mathcal{L}_{\mathrm{risk}}(\theta) + \lambda\,\mathcal{L}_{\mathrm{FP}}(\theta)$ with $\lambda > 0$ and peak penalty
\begin{equation}
\mathcal{L}_{\mathrm{FP}}(\theta) = \mathbb{E}_{\xi^-\sim\mathcal{D}_{\mathrm{succ}}}\!\left[\ell_{\mathrm{BCE}}\!\left(\max_{t\in\xi^-} M_\theta(o_t),\, 0\right)\right],
\label{eq:loss_fp}
\end{equation}
where $\ell_{\mathrm{BCE}}$ denotes binary cross-entropy. This term directly suppresses the worst-case risk spike along every successful rollout. Finally, we independently zero out $x_t$ and $a_{t:t+H}$ with probability $p_{\mathrm{drop}} \in (0, 1)$ \citep{liu2024rdt} during training, preventing kinematic shortcuts, grounding predictions in visual evidence $I_t$, and enabling action-free calibration (Sec.~\ref{sec:method_calib}).

\subsection{Demonstration-Only Alarm Calibration}
\label{sec:method_calib}

Under visual and kinematic shifts to an unseen target task $\mathcal{T}_{\mathrm{tgt}}$, a frozen monitor $M_\theta$ preserves relative risk ranking, yet its absolute score scale drifts, rendering any fixed source-domain threshold brittle. Let $t_0 < t_1 < \dots < t_k$ with $k \ge 0$ denote the periodic monitoring steps within an episode. To suppress single-step jitter without lookahead latency, we smooth the raw score $r_{t_k} = M_\theta(o_{t_k}) \in [0, 1]$ via a causal moving average over up to $W \in \mathbb{N}_+$ recent queries, starting at $j_0 = \max(0, k{-}W{+}1)$ without zero-padding:
\begin{equation}
\bar{r}_{t_k} = \frac{1}{k - j_0 + 1} \sum_{j=j_0}^{k} r_{t_j}.
\label{eq:smooth}
\end{equation}

To adapt the alarm threshold to $\mathcal{T}_{\mathrm{tgt}}$ without target rollouts, failure logs, or policy queries, we evaluate $M_\theta$ on each offline demonstration $\xi \in \mathcal{D}_{\mathrm{demo}}$ using its causal visual and proprioceptive history while explicitly zeroing out the candidate action slot, $a_{t_k:t_k+H} = \mathbf{0}$. This avoids policy--demonstration action shift during calibration and remains in-distribution due to training-time modality dropout (Sec.~\ref{sec:method_monitor}). The worst-case smoothed score across target demonstrations yields
\begin{equation}
\tau = \max_{\xi \in \mathcal{D}_{\mathrm{demo}}} \max_{t_k \in \xi} \bar{r}_{t_k} \in [0, 1],
\label{eq:calib}
\end{equation}
and ReFlex triggers recovery takeover strictly when $\bar{r}_{t_k} > \tau$, establishing a conservative, zero-false-alarm operating point on nominal target executions before deployment.

\subsection{Demo-Anchored Pose-Adaptive Recovery}
\label{sec:method_recovery}

Once an alarm halts $\pi$, the target object's pose often deviates from reference demonstrations and is occluded by the robot's end-effector, preventing blind trajectory replay or immediate re-localization. ReFlex addresses these challenges in three stages using only onboard RGB-D, proprioception, and $\mathcal{D}_{\mathrm{demo}}$:

\noindent\textbf{Retraction and RGB-D Object Clustering.}
The robot first opens its gripper and lifts to a safe height to clear occlusion. We fuse multi-view RGB-D point clouds, filter out the tabletop, gripper regions, and static receptacles, and cluster the remaining points into candidates with 3D centroids $\mathcal{C} = \{c_1, \dots, c_m\} \subset \mathbb{R}^3$ and visual-geometric cues.

\noindent\textbf{Reference Selection and Target Grounding.}
We pair a demonstration $\xi_{\mathrm{demo}} \in \mathcal{D}_{\mathrm{demo}}$ with target cluster $c^* \in \mathcal{C}$ by scene structure. On single-arm tasks, we uniformly sample $\xi_{\mathrm{demo}}$ and disambiguate $c^*$ using demonstration gripper-closure priors $\mathcal{G}_{\mathrm{demo}} \subset \mathbb{R}^3$ and optional estimate $\hat{p}_{\mathrm{coarse}}$:
\begin{equation}
c^* = \arg\min_{c \in \mathcal{C}} \big(\min_{g \in \mathcal{G}_{\mathrm{demo}}}\!\|c{-}g\|_2 + \beta\|c{-}\hat{p}_{\mathrm{coarse}}\|_2\big),
\label{eq:target_sel}
\end{equation}
where $\beta \ge 0$, with $\beta{=}0$ removing dependence on localization supervision. Under OOD layout swaps where spatial priors shift, candidate selection instead pairs object geometry and appearance cues with proximity to the end-effector at the alarm step. On multi-object bimanual tasks, we jointly select $\xi_{\mathrm{demo}}$ and match object targets by solving minimum-cost Hungarian assignment between $\mathcal{C}$ and each demonstration's initial-frame clusters over height, width, RGB color, and planar position.

\noindent\textbf{Segmented Trajectory Adaptation.}
We segment $\xi_{\mathrm{demo}}$ at gripper transitions into manipulation segments, per arm on bimanual platforms, each bounded by grasp step $k_g$ and release step $k_r$ with $k_g < k_r$. In general, each waypoint $T_k{\in}SE(3)$ adapts via $\tilde{T}_k{=}\Delta T_k T_k$ \citep{mandlekar2023mimicgen}, interpolating grasp alignment $\Delta T_g{=}T^*T_{\mathrm{demo}}^{-1}$ from demo pose $T_{\mathrm{demo}}$ to target $T^*$ and release offsets when 6-DoF poses are available. To avoid external 6-DoF trackers in our lightweight RGB-D instantiation, we preserve the demonstration orientation and specialize $\Delta T_k$ to a piecewise-linear translation $d_k \in \mathbb{R}^3$ blending grasp displacement $d_g$ into release displacement $d_r$:
\begin{equation}
d_k = (1 - w_k)\, d_g + w_k\, d_r,
\label{eq:interp}
\end{equation}
where $w_k = \mathrm{clip}\big((k{-}k_g)/\max(1, k_r{-}k_g), 0, 1\big)$. Here $d_g$ shifts the demonstration grasp $p_{\mathrm{demo}}$ to $c^*$, staying planar when object height is fixed and adding vertical offset when support height varies. Meanwhile, $d_r$ captures receptacle shift; when the receptacle is fixed, $d_r = \mathbf{0}$ so $d_k$ decays to zero at release. The robot moves above $c^*$ and executes adapted segments in one pass until completion or step budget, without re-invoking $\pi$ or querying runtime simulator state.
% =====================================================================================================================
% =====================================================================================================================
\section{Preliminary Experiments}
\label{sec:experiments}

We evaluate ReFlex on natural $\pi_{0.5}$ \citep{pi05} rollouts across four benchmarks under two regimes: \emph{leave-one-out (LOO) task onboarding} and \emph{zero-shot OOD shift}. Given $N$ tasks or objects, LOO holds out one target at a time, trains $M_\theta$ on natural rollouts from the remaining $N{-}1$ sources, and transfers it frozen via offline demonstrations alone, rotating across all $N$ targets. This mirrors onboarding new tasks without target failure data while testing every target unseen without cherry-picked splits. On \emph{LIBERO-Object} \citep{liu2023libero}, we run LOO across 4 objects and 560 episodes using the 1.5k checkpoint for ample failures. On \emph{LIBERO-10}, we run LOO across 10 long-horizon tasks over 5 checkpoints and 2 seeds, with 250 test episodes per task. On \emph{LIBERO-PRO} \citep{zhou2025liberopro}, we test zero-shot transfer of one frozen monitor on 500 fresh Spatial swap episodes using the converged 30k checkpoint, plus offline goal and object shifts. On \emph{RoboTwin} \citep{chen2025robotwin2}, we run LOO across 10 bimanual tasks and 800 episodes using the converged 20k checkpoint.

We instantiate $M_\theta$ with LoRA-tuned Qwen3.5-4B\citep{qwen35} ($r{=}32$). Unless noted, $\tau$ is calibrated with zeroed actions (Eq.~\ref{eq:calib}) on all existing target training demos ($|\mathcal{D}_{\mathrm{demo}}|{=}$44--45 LIBERO-Object, 29--49 LIBERO-10, 35--47 orig.\ Spatial, 50 RoboTwin/task), while monitoring scores real $\pi_{0.5}$ actions. Takeovers run single-pass RGB-D adaptation without simulator state; $k$-run baselines hold out $k$ runs (2,000 draws). We report latency, median onset delay, recall (Caught), false alarms (FA), and success.

% === Step 2: III-A Closed-Loop Main Results + Wide Flagship Table I ===
\subsection{Closed-Loop Takeover Across Single-Arm and Bimanual Tasks}
\label{sec:exp_recovery}

\begin{table*}[t]
\centering
\footnotesize
\setlength{\tabcolsep}{7pt}
\caption{Closed-loop task success under demo-only, oracle-free single-pass takeover (\textbf{bold}: best oracle-free per row). $^\dagger$Post-hoc 230-step truncation; $^\ddagger$matched non-alarmed outcomes (Sec.~\ref{sec:exp_recovery}).}
\label{tab:closed_loop}
\begin{tabular}{@{}llcccc@{}}
\toprule
Benchmark (Rollouts, Checkpoint) & Step Budget & Policy ($\pi_{0.5}$) & Alarm $\rightarrow$ Retry & ReFlex (Ours) & Caught / FA \\
\midrule
LIBERO-Object (4 unseen objs, 560 eps, 1.5k) & 400 & 64.6\% & 66.5\% & \textbf{79.7\%} & 156/188 \;/\; 73/372 \\
 & 800 & 66.6\% & 68.3\% & \textbf{83.8\%} & (83\% \;/\; 20\%) \\
\midrule
LIBERO-PRO Spatial Swaps (500 eps, 30k) & 230 & 51.2\% & \textbf{51.4\%} & 50.3\%$^\dagger$ & 154/244 \;/\; 7/256 \\
 & 600 & 54.8\% & 52.1\%$^\ddagger$ & \textbf{61.0\%} & (63\% \;/\; 3\%) \\
\midrule
RoboTwin Bimanual (10 held-out tasks, 800 eps, 20k) & Step cap & 51.5\% & -- & \textbf{57.1\%} & 361/388 \;/\; 56/412 \\
 & Uncapped & 51.5\% & -- & \textbf{57.4\%} & (93\% \;/\; 14\%) \\
\textcolor{gray}{RoboTwin upper bound (oracle object poses)} & \textcolor{gray}{Cap / Uncap} & \textcolor{gray}{--} & \textcolor{gray}{--} & \textcolor{gray}{64.9\% / 66.4\%} & \textcolor{gray}{--} \\
\bottomrule
\end{tabular}
\end{table*}

Table~\ref{tab:closed_loop} summarizes end-to-end closed-loop recovery across all three suites. On unseen LIBERO-Object tasks, resampling $\pi_{0.5}$ from the exact same alarm states improves success by less than 2\,pp, confirming the frozen policy rarely self-recovers after contact fails. In contrast, ReFlex raises success from 64.6\% to \textbf{79.7\%} at 400 steps and 66.6\% to \textbf{83.8\%} at 800 steps. Among alarmed episodes, demo-anchored takeover rescues 69\% of true failures while preserving 86\% of falsely alarmed successes, vs.\ 28\% and 54\% for policy retry. 

Because retraction, localization, and trajectory replay require modest extra horizon, tight nominal step caps can truncate recovery mid-execution, as seen on LIBERO-PRO Spatial swaps with the converged 30k policy. Freezing $M_\theta$ and all localization parameters, alarms fire at a median of 160 steps with only 3\% false alarms, whereas a successful single-pass recovery takes a median of 245 steps; truncating takeover to 230 steps therefore leaves insufficient budget to finish. Given a 600-step budget, ReFlex raises success from 54.8\% to \textbf{61.0\%}, a $+6.2$\,pp gain over the base policy (95\% paired bootstrap CI $[2.8, 9.5]$). Under matched non-alarmed handling, alarm-triggered policy retry instead degrades to 52.1\%, placing ReFlex $+8.9$\,pp ahead and showing that even converged policies still benefit under OOD layout shifts.

On bimanual RoboTwin, each monitor trains on 9 source tasks and transfers frozen to the held-out task, catching \textbf{93\%} of failures while point-cloud matching selects the compatible demonstration. Even within the default step cap, single-pass depth-localized takeover lifts success from 51.5\% to \textbf{57.1\%} ($+5.6$\,pp; 95\% paired bootstrap CI $[3.4, 7.9]$), nearly matching the uncapped 57.4\%. Recovery is bounded by two physical factors rather than monitoring: 21\% of alarmed failures are already off-table or unreachable at alarm time, while the remaining gap to the 64.9\% oracle-pose bound stems mainly from depth-clustering errors in cluttered bimanual workspaces.

% === Step 3: III-B Real-Time Monitoring vs. Frontier VLMs + Table II ===
\subsection{Real-Time Monitoring vs.\ Frontier VLMs}
\label{sec:exp_vlm}

\begin{table}[t]
\centering
\footnotesize
\setlength{\tabcolsep}{3.8pt}
\caption{Real-latency monitoring on 60 LIBERO-Object episodes (40 fail, 20 succ; 3 trials/ep) using the same controller.}
\label{tab:vlm}
\begin{tabular}{@{}lccccc@{}}
\toprule
Monitor & Latency & Caught & FA & Delay & Success \\
\midrule
No monitor ($\pi_{0.5}$) & -- & -- & -- & -- & 33.3\% \\
VLM (w/ net.) & 9.9\,s & 6/40 & \textbf{0/20} & 6.3\,s & 36.7\% \\
VLM (no net.) & 2.4\,s & 25/40 & 3/20 & 2.6\,s & 54.4\% \\
ReFlex (FA-match) & \textbf{0.18\,s} & 27/40 & 3/20 & 1.4\,s & 63.9\% \\
\textbf{ReFlex (demo-cal.)} & \textbf{0.18\,s} & \textbf{33/40} & 5/20 & \textbf{1.1\,s} & \textbf{68.3\%} \\
\bottomrule
\end{tabular}
\end{table}

On a single RTX~5090, $M_\theta$ runs at \textbf{5.5\,Hz} (183\,ms per decision with 5.8\,ms tiling), queried every 5 control steps in LIBERO and every 10 in RoboTwin, staying well within the recovery window in Fig.~\ref{fig:phase_breakdown}b.

Table~\ref{tab:vlm} compares ReFlex with a frontier VLM (\texttt{gpt-6.2-astra}, prompted as in Recova \citep{liu2026recova}) on 60 failure-enriched LIBERO-Object episodes at measured latency using the same controller. With network round-trip, the VLM lags by 6.3\,s and barely beats no monitoring; without it, 2.4\,s inference still causes a 2.6\,s median lag and caps success at 54.4\%. ReFlex reaches \textbf{63.9\%} at the VLM's 3/20 FA and \textbf{68.3\%} under demo calibration. The VLM's lower FA stems from conservative under-triggering, whereas ReFlex leads by $+9.5$\,pp at identical 3/20 FA; slightly higher 5/20 FA still yields a net gain as recovery preserves 86\% of falsely alarmed successes (Sec.~\ref{sec:exp_recovery}), and adding a small margin above $\tau$ or calibrating on successful runs lowers FA to 5\% (Table~\ref{tab:monitor}) without retraining. Despite latency, input, and supervision differences, this comparison shows why compact specialized monitors are critical for closed-loop takeover.

% === Step 4: III-C Cross-Task Transfer & Demo-Only Calibration + Table III ===
\subsection{Cross-Task Transfer and Demo-Only Calibration}
\label{sec:exp_transfer}

\begin{table}[t]
\centering
\footnotesize
\setlength{\tabcolsep}{6pt}
\caption{Frozen cross-task transfer (LIBERO-10: 2-seed mean $\pm$ std), reporting task-mean FA $\downarrow$ / Caught $\uparrow$.}
\label{tab:monitor}
\begin{tabular}{@{}lcc@{}}
\toprule
Metric / Calibration Strategy & LIBERO-10 & RoboTwin \\
\midrule
Held-out tasks & 10 ($\times$2 seeds) & 10 \\
Episode AUROC & $0.962 \pm 0.004$ & $0.964$ \\
\midrule
Source training threshold & 72\% / 99\% & 46\% / 97\% \\
3 successful policy runs & 25\% / 91\% & 25\% / 92\% \\
10 successful policy runs & 9\% / 79\% & 9\% / 81\% \\
20 successful policy runs & 5\% / 70\% & 5\% / 71\% \\
\textbf{Demo-only (ours)} & \textbf{4\% / 74\%} & \textbf{13\% / 93\%} \\
\bottomrule
\end{tabular}
\end{table}

Table~\ref{tab:monitor} evaluates frozen transfer on LIBERO-10 and RoboTwin. Across held-out tasks, $M_\theta$ attains \textbf{0.962} and \textbf{0.964} episode AUROC, confirming clean risk ranking. Yet source thresholds trigger 72\% and 46\% false alarms from score drift. Reusing all pre-existing training demos with zeroed actions removes this shift at zero online rollout cost, matching 20 successful policy runs on LIBERO-10 and beating 10 in recall on RoboTwin.

\subsection{Ablations and Generalization Boundaries}
\label{sec:exp_ablations}

\begin{table}[t]
\centering
\footnotesize
\setlength{\tabcolsep}{4.5pt}
\caption{Ablations and cross-scene transfer on LIBERO.}
\label{tab:ablations}
\begin{tabular}{@{}lc@{}}
\toprule
Setting & Result \\
\midrule
\multicolumn{2}{@{}l}{\emph{Target localization on unseen LIBERO-Object (3\,cm acc.)}} \\
Coarse single-point regression & 53.5\% \\
RGB-D clustering + demo priors ($\beta{=}0$) & 92.0\% \\
RGB-D clustering + priors + coarse ($\beta{=}0.5$) & \textbf{93.1\%} \\
\midrule
\multicolumn{2}{@{}l}{\emph{Monitor supervision \& regularization (LIBERO-10 AUROC)}} \\
Timeout labels $\rightarrow$ contact-event labels & 0.963 $\rightarrow$ \textbf{0.965} \\
Without $\rightarrow$ with modality dropout & 0.955 $\rightarrow$ \textbf{0.962} \\
3 $\rightarrow$ 5 source objects (held-out recall) & 50\% $\rightarrow$ \textbf{58\%} \\
\midrule
\multicolumn{2}{@{}l}{\emph{Cross-family \& visual-scene transfer (episode AUROC)}} \\
Same kitchen (Spatial, Goal, PRO-Spatial \texttt{\_task}) & 0.901--0.985 \\
Goal perturbation (LIBERO-PRO Goal \texttt{\_task}) & 0.798 \\
Unseen visual scenes (LIBERO-PRO Object) & 0.64--0.72 \\
\bottomrule
\end{tabular}
\end{table}

Table~\ref{tab:ablations} isolates localization, supervision, and visual shift. On unseen LIBERO-Object episodes, RGB-D clustering with demonstration grasp priors lifts 3\,cm accuracy from 53.5\% to \textbf{93.1\%} over coarse regression, reaching 92.0\% with priors alone ($\beta{=}0$), removing auxiliary localization labels. For monitor training, contact-event labels match timeout labels in mean AUROC while raising recall on the hardest LIBERO-10 tasks from 66\% to 81\% and 79\% to 89\%. Modality dropout raises transfer AUROC from 0.955 to $0.962 \pm 0.004$ and cuts the LIBERO-Object drop from 0.03 to 0.01 without test time state or action inputs, supporting zeroed-action calibration.

Source diversity also outweighs volume: tripling per-object rollouts shifts AUROC by $\le 0.02$, while expanding from 3 to 5 source objects raises held-out recall from 50\% to 58\%. Finally, $M_\theta$ transfers reliably across task families and goal shifts in the same kitchen, but drops to 0.64--0.72 AUROC, including 0.637 on Object \texttt{\_task}, in unseen LIBERO-PRO Object scenes, defining our visual-generalization boundary.
% =====================================================================================================================
\section{Related Work}
\label{sec:related}

\noindent\textbf{Human-in-the-loop deployment.}
Interactive imitation relies on humans to halt failing policies and supply corrections \citep{kelly2019hgdagger,liu2023sirius}; risk-gated querying \citep{hoque2021thriftydagger} lowers oversight load, yet recovery remains manual. ReFlex automates both intervention and recovery without human takeover.

\noindent\textbf{VLM supervisors and failure reasoning.}
Foundation models explain or reason over failures \citep{liu2023reflect,duan2024aha} and orchestrate online recovery \citep{liu2026recova,yi2026dimure}, yet multi-second latency misses the sub-second contact window. ReFlex instead runs a compact 5.5\,Hz monitor for real-time takeover.

\noindent\textbf{Runtime failure detection.}
Prior monitors flag OOD deviations \citep{schneider2026rafail,xu2025faildetect}, track policy consistency and progress \citep{agia2024sentinel}, or probe internal VLA features \citep{gu2025safe,ma2026failurespot}, but typically stay open-loop or require target rollouts for calibration. ReFlex trains once on contact events, calibrates solely from demos, and closes the recovery loop.

\noindent\textbf{Object-centric recovery and demo reuse.}
Prior work transforms object-centric segments for offline data generation \citep{mandlekar2023mimicgen}, aligns demos visually for one-shot imitation \citep{dipalo2024dinobot}, or retrieves trajectories upon action disagreement \citep{chen2026resettle}. ReFlex instead triggers online single-pass RGB-D demo adaptation via a learned contact monitor without simulator state.

% =====================================================================================================================
\section{Stage-2 Plan}
\label{sec:stage2}

Stage-1 results motivate three Stage-2 priorities.

\noindent\textbf{Localization and Pose Recovery.}
On LIBERO-Object, recovery rescues 91.6\% of upright caught failures but only 3.2\% of the 31/156 cases tilted beyond $45^\circ$. Rigid $SE(3)$ replay handles yaw, whereas toppled objects risk table collisions under naive rotation. We will improve cluttered 3D localization, add demo-referenced yaw adaptation, and pair it with collision-aware uprighting or re-grasp primitives.

\noindent\textbf{Cross-Scene and Real-World Transfer.}
While $M_\theta$ transfers reliably in familiar kitchens, AUROC drops in unseen visual scenes (Table~\ref{tab:ablations}). We will scale source visual diversity for zero-shot OOD transfer, diagnose sim-to-real score shifts on physical rollouts, validate demo-only calibration on real demos, and test whether limited mixed sim-and-real data closes the gap.

\noindent\textbf{Controlled OOD Self-Improvement.}
Closing the loop on Sec.~\ref{sec:intro}, we will collect ReFlex's recovery trajectories on tasks with validated gains (e.g., LIBERO-Object, RoboTwin) to fine-tune the base policy, comparing against data-matched demos and successful rollouts to isolate OOD failure-state correction gains.
\bibliographystyle{plainnat}
\bibliography{references}

@inproceedings{black2025pi0,
  title     = {$\pi_0$: A Vision-Language-Action Flow Model for General Robot Control},
  author    = {Kevin Black and Noah Brown and Danny Driess and Adnan Esmail and Michael Equi and Chelsea Finn and others},
  booktitle = {Robotics: Science and Systems (RSS)},
  year      = {2025},
  note      = {arXiv:2410.24164}
}

@misc{pi05,
  title         = {$\pi_{0.5}$: a Vision-Language-Action Model with Open-World Generalization},
  author        = {{Physical Intelligence} and Kevin Black and Noah Brown and others},
  year          = {2025},
  eprint        = {2504.16054},
  archivePrefix = {arXiv}
}

@inproceedings{liu2023libero,
  title     = {{LIBERO}: Benchmarking Knowledge Transfer for Lifelong Robot Learning},
  author    = {Bo Liu and Yifeng Zhu and Chongkai Gao and Yihao Feng and Qiang Liu and Yuke Zhu and Peter Stone},
  booktitle = {Advances in Neural Information Processing Systems (NeurIPS)},
  volume    = {36},
  pages     = {44776--44791},
  year      = {2023},
  note      = {arXiv:2306.03310}
}

@misc{zhou2025liberopro,
  title         = {{LIBERO-PRO}: Towards Robust and Fair Evaluation of Vision-Language-Action Models Beyond Memorization},
  author        = {Xueyang Zhou and Yangming Xu and Guiyao Tie and Yongchao Chen and Guowen Zhang and Duanfeng Chu and Pan Zhou and Lichao Sun},
  year          = {2025},
  eprint        = {2510.03827},
  archivePrefix = {arXiv}
}

@misc{chen2025robotwin2,
  title         = {{RoboTwin} 2.0: A Scalable Data Generator and Benchmark with Strong Domain Randomization for Robust Bimanual Robotic Manipulation},
  author        = {Tianxing Chen and Zanxin Chen and Baijun Chen and others},
  year          = {2025},
  eprint        = {2506.18088},
  archivePrefix = {arXiv}
}

@misc{liu2024rdt,
  title         = {{RDT-1B}: a Diffusion Foundation Model for Bimanual Manipulation},
  author        = {Songming Liu and Lingxuan Wu and Bangguo Li and Hengkai Tan and Huayu Chen and Zhengyi Wang and Ke Xu and Hang Su and Jun Zhu},
  year          = {2024},
  eprint        = {2410.07864},
  archivePrefix = {arXiv}
}

@inproceedings{liu2023reflect,
  title     = {{REFLECT}: Summarizing Robot Experiences for Failure Explanation and Correction},
  author    = {Zeyi Liu and Arpit Bahety and Shuran Song},
  booktitle = {Conference on Robot Learning (CoRL)},
  year      = {2023},
  note      = {arXiv:2306.15724}
}

@inproceedings{duan2024aha,
  title     = {{AHA}: A Vision-Language-Model for Detecting and Reasoning Over Failures in Robotic Manipulation},
  author    = {Jiafei Duan and Wilbert Pumacay and Nishanth Kumar and Yi Ru Wang and Shulin Tian and Wentao Yuan and Ranjay Krishna and Dieter Fox and Ajay Mandlekar and Yijie Guo},
  booktitle = {International Conference on Learning Representations (ICLR)},
  year      = {2025},
  note      = {arXiv:2410.00371}
}

@inproceedings{agia2024sentinel,
  title     = {Unpacking Failure Modes of Generative Policies: Runtime Monitoring of Consistency and Progress},
  author    = {Christopher Agia and Rohan Sinha and Jingyun Yang and Zi-ang Cao and Rika Antonova and Marco Pavone and Jeannette Bohg},
  booktitle = {Conference on Robot Learning (CoRL)},
  year      = {2024},
  note      = {arXiv:2410.04640}
}

@inproceedings{xu2025faildetect,
  title     = {Can We Detect Failures Without Failure Data? Uncertainty-Aware Runtime Failure Detection for Imitation Learning Policies},
  author    = {Chen Xu and Tony Khuong Nguyen and Emma Dixon and Christopher Rodriguez and Patrick Miller and Robert Lee and Paarth Shah and Rares Ambrus and Haruki Nishimura and Masha Itkina},
  booktitle = {Robotics: Science and Systems (RSS)},
  year      = {2025},
  note      = {arXiv:2503.08558}
}

@inproceedings{gu2025safe,
  title     = {{SAFE}: Multitask Failure Detection for Vision-Language-Action Models},
  author    = {Qiao Gu and Yuanliang Ju and Shengxiang Sun and Igor Gilitschenski and Haruki Nishimura and Masha Itkina and Florian Shkurti},
  booktitle = {Advances in Neural Information Processing Systems (NeurIPS)},
  year      = {2025},
  note      = {arXiv:2506.09937}
}

@misc{liu2026recova,
  title         = {{Recova}: Agent-Guided Failure Recovery for Autonomous Robotic Manipulation},
  author        = {Isabella Liu and An-Chieh Cheng and Johan Bjorck and Zhiding Yu and Hongxu Yin and Jan Kautz and Linxi Fan and Yuke Zhu and Sifei Liu},
  year          = {2026},
  eprint        = {2610.01178},
  archivePrefix = {arXiv}
}

@inproceedings{kelly2019hgdagger,
  title     = {{HG-DAgger}: Interactive Imitation Learning with Human Experts},
  author    = {Michael Kelly and Chelsea Sidrane and Katherine Driggs-Campbell and Mykel J. Kochenderfer},
  booktitle = {IEEE International Conference on Robotics and Automation (ICRA)},
  year      = {2019},
  note      = {arXiv:1810.02890}
}

@inproceedings{hoque2021thriftydagger,
  title     = {{ThriftyDAgger}: Budget-Aware Novelty and Risk Gating for Interactive Imitation Learning},
  author    = {Ryan Hoque and Ashwin Balakrishna and Ellen Novoseller and Albert Wilcox and Daniel S. Brown and Ken Goldberg},
  booktitle = {Conference on Robot Learning (CoRL)},
  series    = {Proceedings of Machine Learning Research},
  volume    = {164},
  pages     = {598--608},
  year      = {2021}
}

@inproceedings{liu2023sirius,
  title     = {Robot Learning on the Job: Human-in-the-Loop Autonomy and Learning During Deployment},
  author    = {Huihan Liu and Soroush Nasiriany and Lance Zhang and Zhiyao Bao and Yuke Zhu},
  booktitle = {Robotics: Science and Systems (RSS)},
  year      = {2023},
  note      = {arXiv:2211.08416}
}

@inproceedings{mandlekar2023mimicgen,
  title     = {{MimicGen}: A Data Generation System for Scalable Robot Learning using Human Demonstrations},
  author    = {Ajay Mandlekar and Soroush Nasiriany and Bowen Wen and Iretiayo Akinola and Yashraj Narang and Linxi Fan and Yuke Zhu and Dieter Fox},
  booktitle = {Conference on Robot Learning (CoRL)},
  year      = {2023},
  note      = {arXiv:2310.17596}
}

@misc{schneider2026rafail,
  title         = {{RAFAIL}: Relationship-Aware Failure Detection for Robotic Manipulation},
  author        = {Loris Schneider and Edgar Welte and Rania Rayyes},
  year          = {2026},
  eprint        = {2609.18324},
  archivePrefix = {arXiv}
}

@misc{yi2026dimure,
  title         = {{DiMuRe}: Diagnosis-Guided Multilevel Recovery for Robotic Task Execution},
  author        = {Renkai Yi and Yuwei Wu and Haoyu Zhang and Penghao Dai and Zhi Gao and Jin Chen and Che Sun},
  year          = {2026},
  eprint        = {2611.04226},
  archivePrefix = {arXiv}
}

@misc{chen2026resettle,
  title         = {{RESETTLE}: Robotic Recovery through Disagreement-Triggered Retrieval and Efficient Corrective Control},
  author        = {Yuxin Chen and Senqiao Yang and Zixuan Wang and Jinhui Ye and Changsheng Lu and Pengguang Chen and Shu Liu and Zhuotao Tian and Jiaya Jia},
  year          = {2026},
  eprint        = {2610.12185},
  archivePrefix = {arXiv}
}

@misc{ma2026failurespot,
  title         = {{FailureSpot}: Label-Efficient Timestamp-Level Failure Detection for Vision-Language-Action Models},
  author        = {Jie Ma and Zongxi Liu and Yi Zhu},
  year          = {2026},
  eprint        = {2609.04277},
  archivePrefix = {arXiv}
}

@inproceedings{dipalo2024dinobot,
  title     = {{DINOBot}: Robot Manipulation via Retrieval and Alignment with Vision Foundation Models},
  author    = {Norman Di Palo and Edward Johns},
  booktitle = {IEEE International Conference on Robotics and Automation (ICRA)},
  year      = {2024},
  note      = {arXiv:2402.13181}
}

@misc{qwen35,
  title  = {{Qwen3.5}: Towards Native Multimodal Agents},
  author = {{Qwen Team}},
  month  = {February},
  year   = {2026},
  url    = {https://qwen.ai/blog?id=qwen3.5}
}

\end{document}